\documentclass[letterpaper]{article}
\PassOptionsToPackage{table}{xcolor}
\usepackage[preprint]{aaai2027-preprint}
\usepackage[hyphens]{url}
\usepackage{graphicx}
\usepackage{natbib}
\usepackage{caption}
\usepackage{multirow}
\usepackage{amsmath}
\usepackage{booktabs}
\usepackage{amssymb}
\usepackage{xspace}
\newcommand{\eg}{\textit{e.g.}\xspace}
\usepackage{fontawesome}
\usepackage{tcolorbox}
\tcbuselibrary{skins,breakable}
\definecolor{mygray}{gray}{.9}
\definecolor{mygreen}{RGB}{93,173,85}
\definecolor{logocolor}{RGB}{0,207,205}
\definecolor{tocred}{HTML}{E74D3B}
\definecolor{tocgreen}{HTML}{3C8D5A}
\definecolor{mycitecolor}{HTML}{5A9E6F}
\definecolor{mylinkcolor}{HTML}{E74D3B}
\definecolor{myurlcolor}{HTML}{980000}
\definecolor{mywarning}{RGB}{233,144,61}
\definecolor{mydarkgreen}{HTML}{6a994e}
\definecolor{green(pigment)}{rgb}{0.0, 0.65, 0.31}

\usepackage[colorlinks=true,linkcolor=mylinkcolor,citecolor=mycitecolor,urlcolor=myurlcolor]{hyperref}

\definecolor{oursgreen}{HTML}{3C8D5A}
\definecolor{oursblue}{HTML}{A9D4FF}
\definecolor{ourspurple}{HTML}{DDB7F6}
\newcommand{\TEA}{\textcolor{oursgreen}{\textbf{\textit{TEA}}}\xspace}
\DeclareRobustCommand{\teaicon}{%
  \raisebox{-0.6em}{\includegraphics[height=2.4em]{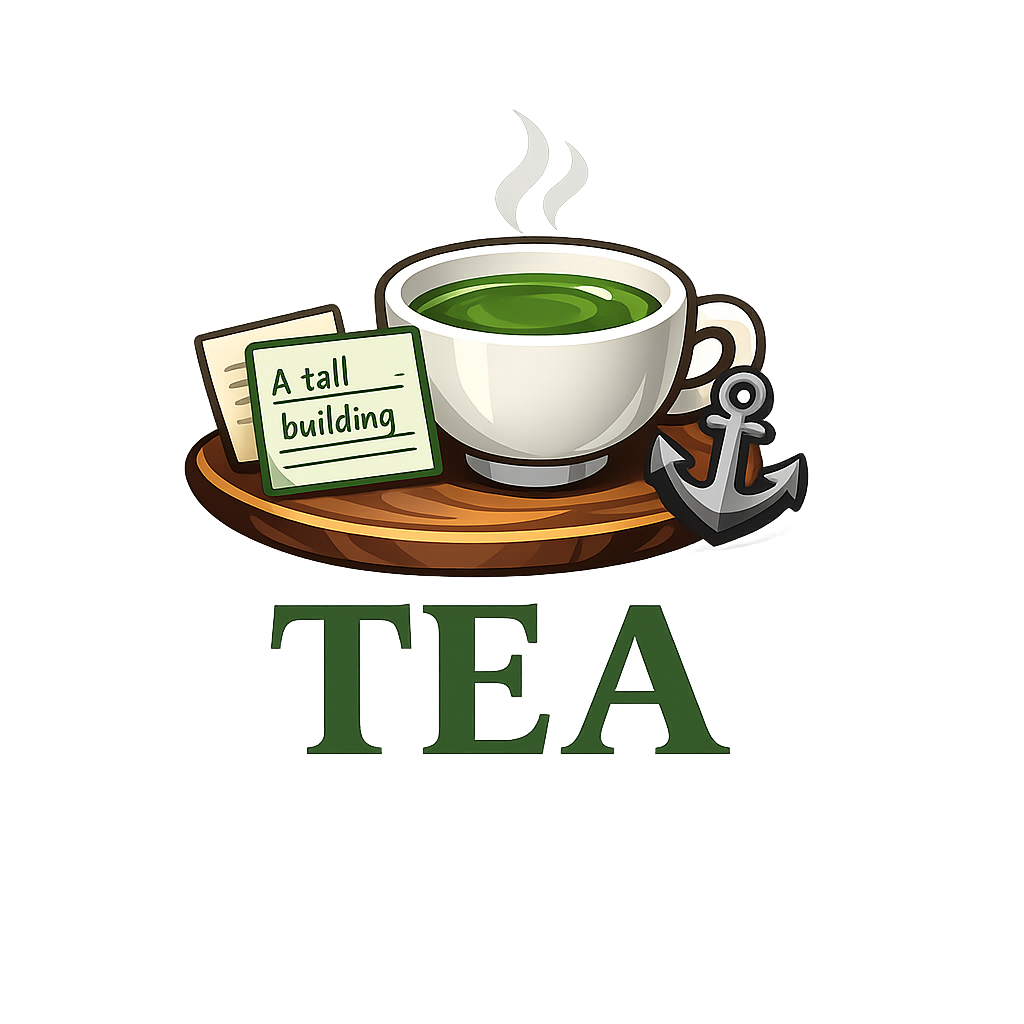}}%
}
\title{\teaicon\TEA: Template Evolution-and-Allocation for Open-Vocabulary Domain Generalized Segmentation in Urban Scenes}

\author {
    Shuo Jin\textsuperscript{\rm 1,\rm 2},
    Hao Zhu\textsuperscript{\rm 3},
    Siyue Yu\textsuperscript{\rm 1}\corresponding,
    Yi Dong\textsuperscript{\rm 2},
    Meiqin Liu\textsuperscript{\rm 4},
    Chao Yao\textsuperscript{\rm 5},
    Jimin Xiao\textsuperscript{\rm 1}
}
\affiliations {
    \textsuperscript{\rm 1}Academy of Artificial Intelligence and Advanced Technology, Xi'an Jiaotong-Liverpool University\\
    \textsuperscript{\rm 2}School of Computer Science and Informatics, University of Liverpool\\
    \textsuperscript{\rm 3}Institute of Computing Technology, Chinese Academy of Sciences\\
    \textsuperscript{\rm 4}Institute of Information Science, Beijing Jiaotong University\\
    \textsuperscript{\rm 5}School of Computer \& Communication Engineering, University of Science and Technology Beijing\\
}

\begin{document}

\maketitle

\begin{abstract}
Open-vocabulary domain generalization in semantic segmentation (OVDG-SS) aims to segment objects under unseen categories and domains. Previous methods primarily address domain shifts by optimizing visual representations, either through source-domain training or training-free refinement. However, as visual representations become increasingly reliable, little attention is paid to whether text guidance remains reliable for image-text alignment under domain shifts. In this work, we address OVDG-SS from the perspective of text guidance in a training-free manner. Building on frozen \texttt{dino.txt}, which provides reliable visual representations, our analysis reveals that the static text template is a key bottleneck for image-text dense alignment under various domain shifts. To address this issue, we propose a simple yet effective \textcolor{oursgreen}{\textit{\textbf{T}}}emplate \textcolor{oursgreen}{\textit{\textbf{E}}}volution-and-\textcolor{oursgreen}{\textit{\textbf{A}}}llocation  (\TEA) framework. \TEA first uses a large language model (LLM) to generate diverse candidate text templates, and then performs anchor-gated selection to construct a compact evolved template pool without annotated supervision. To further adapt the evolved templates to diverse visual representations under domain shifts, \TEA introduces an adaptive-weighted allocation strategy, which dynamically reweights templates according to patch-template relations to reduce cross-modal mismatch. Extensive experiments across various benchmarks show that \TEA substantially enhances image-text alignment, outperforming the training-free state-of-the-art (SOTA) method by 5.4\% mIoU.
\href{https://kimsure.github.io/TEA}{Our code will be publicly available at GitHub \faGithub}.
\end{abstract}

\section{Introduction}
\label{sec:introduction}

Open-vocabulary semantic segmentation (OVSS) aims to segment images with arbitrary categories via a vision-language model (VLM)~\cite{clip,siglip,align} rather than a closed-set label space. This is particularly important for urban scene understanding, where long-tail objects and dataset-specific categories frequently appear across different benchmarks. However, such an application involves not only an open-vocabulary problem but also a domain generalization problem, in which weather, illumination, and context vary substantially across benchmarks and disrupt dense vision-language inference. Recent works~\cite{chen2025leveraging,ovdg} formalize this challenge as open-vocabulary domain generalization in semantic segmentation (OVDG-SS), where the model must handle both unseen domains and unseen categories.

Existing OVDG-SS solutions~\cite{ovdg,chen2025leveraging} are primarily training-based. The recent study~\cite{ovdg} shows that domain shift can distort image-text correlations and proposes S$^2$-Corr to refine noisy correlations using a state-space model. Nevertheless, it relies on source-domain optimization, where extra distribution shifts require further adaptation. A natural alternative is the training-free paradigm~\cite{corrclip,cliptrase,resclip}, which keeps the VLM frozen to maintain the generalization ability and avoids mask supervision. These methods typically alleviate the feature fragmentation issue~\cite{clipself,wang2025declip} through feature affinity refinement or SAM-based post-processing~\cite{sam,sam2} to improve spatial awareness. Yet, they incur extra inference costs and mainly focus on natural images. Under domain shifts, the fragmentation issue is further amplified and results in degraded image-text alignment~\cite{ovdg}.

\begin{figure*}[!ht]
  \centering
  \includegraphics[width=0.97\textwidth]{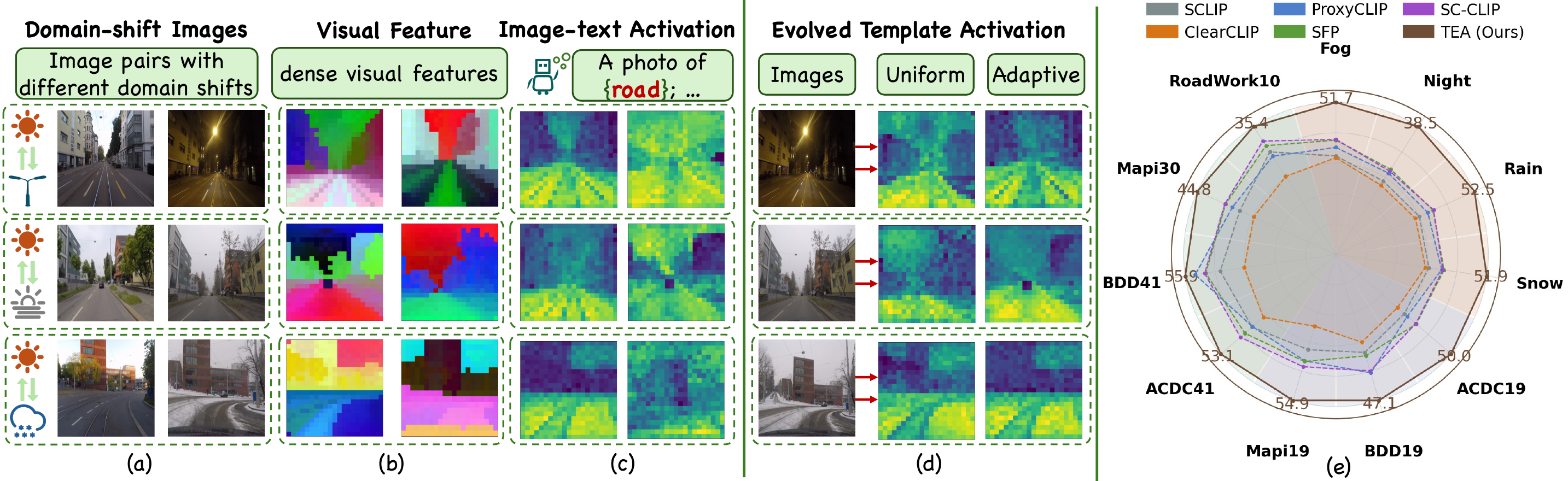}
  \caption{(a) Domain-shift image pairs. (b) Comparison of visual features under different conditional domain shifts. (c) Comparison of text-to-image activations across domain shifts. (d) Comparison of text-to-image activations on domain-shifted images with diverse text templates and aggregation. (e) Comparison of segmentation results on various benchmarks.}
  \label{fig:intro}
\end{figure*}
Such a bottleneck motivates a shift from CLIP-based to DINO-based VLMs. Unlike CLIP, DINO-style self-supervision preserves strong patch-level structure and local discriminability for dense vision-language inference. Among them, \texttt{dino.txt}~\cite{dinotxt} offers a strong foundation for OVDG-SS. It employs the visual representation derived from DINOv3~\cite{dinov3} to align with an open-vocabulary text encoder in the same embedding space.
By virtue of this design, \texttt{dino.txt} maintains transferable spatial cues with a simple attention correction~\cite{zhu2026vip}. As shown in Figure~\ref{fig:intro}~(b), the visual features of \texttt{dino.txt} exhibit consistent clustering patterns across multiple degraded scenarios, showing that it preserves spatial awareness under domain shifts. Once the visual representation becomes reliable, the key bottleneck turns to whether the text prompts can provide the right semantic anchors.

In particular, existing methods~\cite{cho2024cat,wang2026normal,jiao2024collaborative,sfp,cass,wang2026fgpt} construct text prompts by combining category names with manually designed templates that are shared across different domains and inputs. However, these static templates leave suboptimal image-text alignment in OVDG-SS.
\textbf{\textit{First}}, these templates are inherently generic and fail to cover the various visual contexts derived from domain shifts (\eg, night, fog, snow). As shown in Figure~\ref{fig:intro}~(c), using the same generic prompt leads to activation deviations between normal and domain-shifted images, where the semantic region of \textit{road} is insufficiently activated. \textbf{\textit{Second}}, since domain-shifted inputs exhibit diverse visual contexts that require different textual guidance, the evolved templates should be adaptively matched to the input image rather than treated equally. As shown in Figure~\ref{fig:intro}~(d), when using the evolved templates, adaptive allocation produces more discriminative image-text activations than uniform aggregation.

\label{intro:method}
To address these challenges, we present a \textcolor{oursgreen}{\textit{\textbf{T}}}emplate \textcolor{oursgreen}{\textit{\textbf{E}}}volution-and-\textcolor{oursgreen}{\textit{\textbf{A}}}llocation (\textbf{\TEA}) framework for OVDG-SS in a training-free manner. Specifically, we first employ LLMs to generate diverse text templates as a candidate pool, with category names serving as queries. We then perform anchor-gated selection to filter out an evolved template set from candidate templates without annotated supervision. These operations enable template evolution toward broader domain coverage. Next, to better aggregate the evolved templates and adapt them to diverse visual contexts under different domains, we further introduce adaptive-weighted allocation. It dynamically estimates adaptive weights from patch-template evidence and aggregates the evolved templates into weighted text embeddings for more reliable dense prediction.

We conduct comprehensive experiments for evaluation, and our \TEA yields substantial improvements among multiple benchmarks covering diverse scenarios. The results show that \TEA outperforms the training-free SOTA by 6.8\% mIoU and the training-based SOTA by 5.4\% mIoU on ACDC-19. As illustrated in Figure~\ref{fig:intro}~(e), our method consistently surpasses training-free methods across all evaluated domain-generalization benchmarks.
These gains indicate that template evolution and adaptive-weighted allocation are both important for mitigating the image-text gap under different domain shifts. Our contributions are summarized as follows.

\begin{itemize}
    \item We identify key bottlenecks in the image-text alignment for OVDG-SS, where static text templates limit domain coverage and unified template allocation fails to match diverse domain-shifted visual contexts.
    \item We propose a \textit{\textbf{T}}emplate \textit{\textbf{E}}volution-and-\textit{\textbf{A}}llocation (\TEA) framework for training-free OVDG-SS, which uses LLM-generated candidate templates, along with anchor-gated selection and adaptive-weighted allocation to expand textual domain coverage without annotated supervision.
    \item The proposed \TEA framework successfully mitigates image-text mismatch and achieves stronger performance across multiple OVDG-SS benchmarks while maintaining the original zero-shot ability.
\end{itemize}

\section{Related Work}
\label{sec:related_work}

\noindent
\textbf{Vision-language models.}
VLMs learn transferable visual representations by aligning images with text supervision. CLIP~\cite{clip} and ALIGN~\cite{align} establish the contrastive image-text pretraining paradigm, enabling zero-shot recognition through text prompts. More recent models~\cite{siglip,internvl,yu2026deep,jin2026talent} improve the objective or scalability. These models provide strong open-vocabulary recognition ability yet are primarily optimized for image-level alignment, making dense prediction difficult. To improve spatial awareness, recent VLMs incorporate dense or self-supervised visual priors. The TIPS series~\cite{tips,tipsv2} introduces spatially aware text-image pretraining, and \texttt{dino.txt}~\cite{dinotxt} aligns a text encoder with frozen DINO features for both image-level and pixel-level vision-language alignment. In this work, we build on \texttt{dino.txt}~\cite{dinotxt} with a frozen backbone for strong visual features and focus on the textual challenge.

\noindent
\textbf{Open-vocabulary semantic segmentation.}
OVSS extends VLMs from image-level recognition to pixel-level prediction. Training-based methods usually adapt CLIP with mask supervision to improve the correlation modeling: CAT-Seg~\cite{cho2024cat} performs cost aggregation, and ODISE~\cite{odise} uses diffusion~\cite{ddim} priors for spatial perception. These methods obtain strong performance yet depend on mask supervision or additional learned modules.
Training-free methods avoid weight updates and directly exploit pretrained VLMs during inference. MaskCLIP~\cite{maskclip} extracts dense labels from CLIP, while other methods~\cite{cliptrase,sfp,resclip,li2026target} modify or calibrate CLIP attention to improve dense localization. Some methods~\cite{proxyclip,jin2023kernel,corrclip,trident,he2026tf,zhu2026tag} incorporate an external visual foundation model (VFM) to improve spatial correlations. Recently, several methods focus on textual guidance to improve image-text alignment. FLOSS~\cite{floss} identifies class-specific template experts from a fixed prompt bank, while VIP~\cite{zhu2026vip} focuses on resolving the semantic ambiguity of class names by generating class-specific aliases and refining their aggregation for general OVSS. In contrast, our work targets the challenging OVDG-SS, where the primary issue is not semantic ambiguity but the lack of domain-aware textual contexts. Accordingly, we evolve transferable domain-aware templates and adaptively allocate them to improve dense vision-language prediction.

\noindent
\textbf{Domain-generalized semantic segmentation.}
Domain-generalized semantic segmentation (DGSS) aims to obtain a segmentation model that generalizes to unseen target domains without target-domain supervision. Early approaches~\cite{ibnnet,robustnet,zhao2026towards,zhao2025secov2} improve robustness by reducing style sensitivity.
Recently, some works further study open-vocabulary domain generalization. Particularly, S$^2$-Corr~\cite{ovdg} shows that urban domain shifts distort image-text correlations, while Vireo~\cite{chen2025leveraging} exploits extra geometric cues to extract domain-invariant structural features to enhance OVDG-SS. Yet, these methods rely on source-domain training. In contrast, our work addresses OVDG-SS from the text branch in a training-free manner.

\noindent
\textbf{Text prompt refinement for VLMs.}
Text prompts are critical for transferring VLMs to downstream tasks. A common solution is to generate learnable prompts~\cite{wang2026plug,wang2026fgpt}. CoOp~\cite{coop} and CoCoOp~\cite{cocoop} optimize continuous context tokens to improve generalization. Another solution aims at improving textual descriptions. DCLIP~\cite{dclip} and CuPL~\cite{cupl} use LLMs to generate class-descriptive prompts for zero-shot classification. Meta-Prompting~\cite{metaprompt} further automates LLM-based prompt generation, while further work~\cite{baltzi2026beyond} demonstrates its effectiveness on broader domains and shows that LLM-generated text prompts also introduce noise.
However, these methods primarily target image-level recognition or rely on a fixed set of text prompts across various visual contexts. Our method extends textual refinement to dense patch alignment and emphasizes the influence of templates on domain shifts.

\begin{figure*}[!ht]
  \centering
  \includegraphics[width=0.95\textwidth]{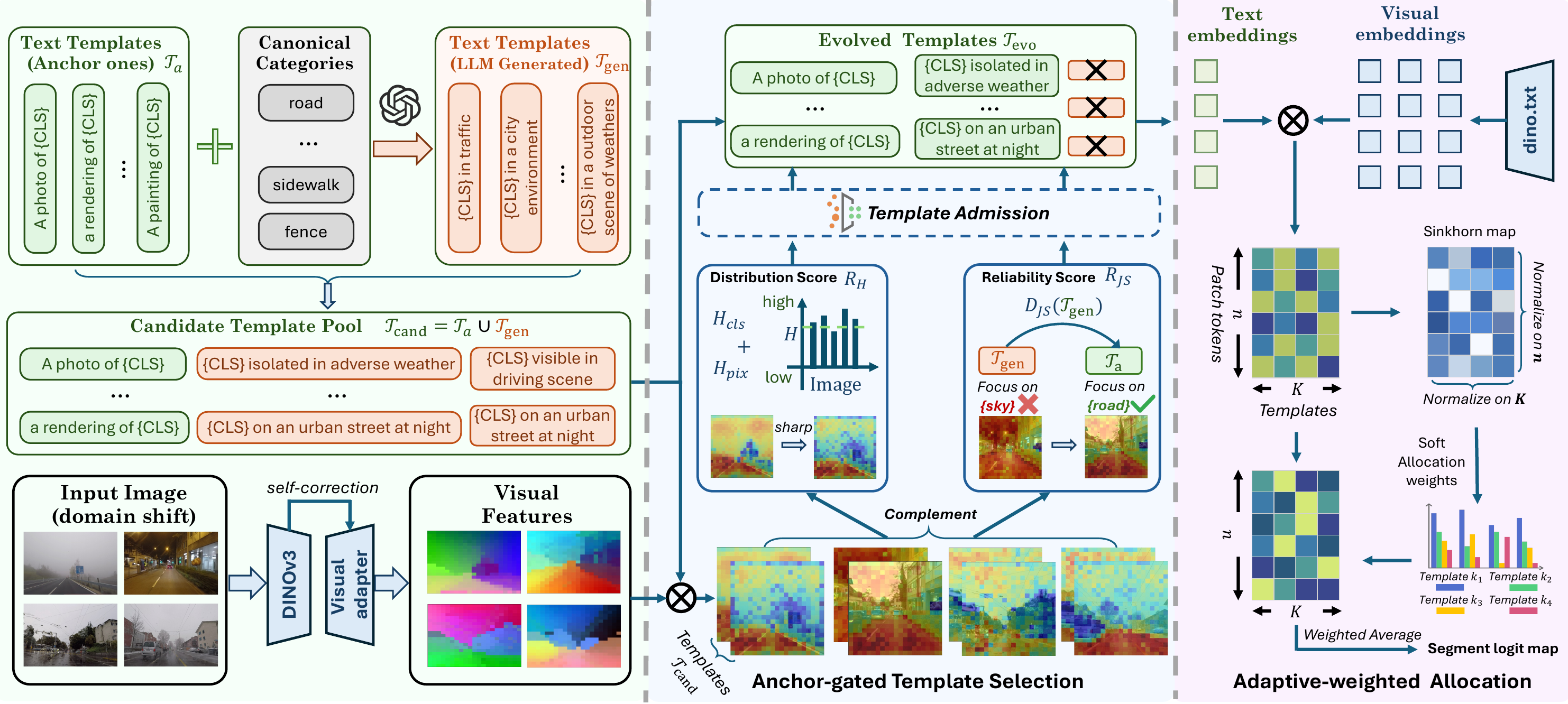}
  \caption{Overview of \TEA. The LLM-driven template generation \textcolor{oursgreen}{(green part)} and anchor-gated selection \textcolor{oursblue}{(blue part)} constitute the template evolution, while the adaptive-weighted allocation \textcolor{ourspurple}{(purple part)} enables reliable predictions.}
  \label{fig:method}
\end{figure*}

\section{Method}
\label{sec:method}

In this section, we begin by formulating the training-free OVSS under the \texttt{dino.txt} paradigm. The following parts respectively present three components of our method. As illustrated in Figure~\ref{fig:method}, \TEA first leverages an LLM to generate diverse domain-aware templates. It then performs anchor-gated template selection to refine the candidate templates into evolved templates with broader domain coverage. Finally, adaptive-weighted template allocation dynamically aggregates the evolved templates according to visual contexts, producing more reliable text guidance for dense prediction.

\subsection{Preliminaries}
\label{subsec:preliminaries}

\textbf{dino.txt for dense prediction.}
\texttt{dino.txt} adopts a dual-tower design that encodes images and texts independently.
Given an image, the frozen DINOv3 first produces backbone patch tokens as $\mathcal{F}=\{f_n\}_{n=1}^{N} \in \mathbb{R}^{N \times d}$ where $N=hw$ ($h$ and $w$ are height and width of a feature map) denotes the patch number and $d$ denotes the channel number. $\mathcal{F}$ is then fed into a lightweight visual adapter, producing dense patch tokens $\mathcal{V}=\{v_n\}_{n=1}^{N} \in \mathbb{R}^{N \times d}$. Since the global contrastive learning of \texttt{dino.txt} harms the spatial awareness of $\mathcal{V}$, we follow a previous strategy~\cite{zhu2026vip} that employs attention correction to recover the inherent spatial awareness without introducing extra parameters. In particular, the self-attention weights in the visual adapter are replaced with the self-similarity map derived from $\mathcal{F}$, which is formulated as:
\begin{equation}
\mathit{Attn} = \mathrm{softmax}\left(\frac{\mathcal{F}\mathcal{F}^\top}{\sqrt{d}}\right),
~ \mathit{Attn}\in\mathbb{R}^{hw\times hw}.
\end{equation}
Then, $\mathit{Attn}$ is used to generate the dense patch tokens $\mathcal{V}$. Unless otherwise specified, all subsequent \texttt{dino.txt} frameworks follow this correction procedure.

For the text branch, given category $c$ (\emph{e.g.}, \textit{Road})  and a text template $t_k$ (\emph{e.g.}, ``a photo of \{category\}''), we instantiate the text prompt ($t_k(c)=$ ``a photo of \{\textit{Road}\}'') and use the  text encoder of \texttt{dino.txt} to encode it into a normalized text feature $e_{c,k} \in \mathbb{R}^{1 \times d}$. After that, the dense image-text activation is computed as:
\begin{equation}
p_{c}(t_k)=\mathrm{cos}\left(\mathcal{V}, e_{c,k}\right),\quad p_{c}(t_k)\in\mathbb{R}^{N\times 1},
\label{eq:raw_patch_text_similarity}
\end{equation}
where $p_{c}(t_k)$ is the image-text similarity map, $\mathrm{cos} (\cdot)$ denotes the cosine similarity computation. Stacking all categories and applying the $\mathrm{softmax}$ operation along the class dimension gives $p(t_k)\in\mathbb{R}^{N \times C}$ ($C$ is the number of classes).
For a template set $\mathcal{T}$, we aggregate multiple templates as:
\begin{equation}
P(\mathcal{T}) =
\frac{1}{K}\sum_{k=1}^K\left(p(t_k)\right),\quad P(\mathcal{T})\in\mathbb{R}^{N\times C},
\label{eq:template_set_logit}
\end{equation}
where $K$ denotes the template number. Finally, the prediction is obtained by an argmax operation:
\begin{equation}
Seg=\arg\max_{C} \left(P(\mathcal{\mathcal{T}})\right).
\label{eq:seg}
\end{equation}
The frozen \texttt{dino.txt} segmentor performs OVSS by dense image-text matching. As discussed above, generic text templates fail to cover severely shifted domain context. Our method focuses on how to evolve the template $\mathcal{T}$ and aggregate it for reliable dense prediction under domain shifts.

\subsection{Text Template Generation}
\label{subsec:template_generation}
Rather than relying on a fixed template bank, we construct a richer candidate pool by querying an LLM to expand the domain capacity over the text space.
Specifically, we provide an LLM with the canonical semantic categories and instruct it to generate domain-aware text templates, which allows the generated templates to capture diverse visual contexts with different semantic concepts.
Concretely, we query an LLM with the following format:
\begin{quote}
\small
\noindent
\colorbox{oursgreen!5}{%
    \parbox{\dimexpr\linewidth-2\fboxsep\relax}{%
        \textcolor{oursgreen}{\textbf{Query:}}
        \textit{Generate 20 image-caption-style textual
        context sentences for urban-style scenes with
        \{category\}, covering concrete visual
        variants under various domain shifts.}
    }%
}
\end{quote}
Here, \{category\} is the complete category vocabulary. We deliberately request \emph{image-caption style phrases} rather than long descriptive sentences, since the dense image-text matching benefits from short, visually grounded text prompts. In contrast, long-form descriptions and category descriptors introduce noise and lead to performance degradation in dense prediction tasks~\cite{huang2026llm2clip}.

The generated templates cover several complementary forms: semantic refinement, concrete visual instantiation, and richer domain context. We retain the generated templates as a candidate pool and then merge them with the original ones. Let $\mathcal{T}_a$ denote the original templates as the anchor set, $\mathcal{T}_{\mathrm{gen}}$ denote the generated one, and $\mathcal{T}_{\mathrm{cand}}=\mathcal{T}_a\cup\mathcal{T}_{\mathrm{gen}}$ denotes the candidate template set. The detailed samples are provided in the Supplementary Material.

\paragraph{Challenge.}
Although $\mathcal{T}_{\mathrm{cand}}$ expands the text representation, directly using all generated templates is not guaranteed to resolve the domain coverage problem derived from static text templates, which is analyzed in the Supplementary Material. As discussed before, generated templates can also diffuse dense activations and even enlarge the image-text alignment gap. Therefore, we do not admit all candidates.

\subsection{Anchor-gated Selection}
\label{subsec:selection}

The generated pool $\mathcal{T}_{\mathrm{cand}}$ is designed to cover diverse domain contexts, but not every generated template is beneficial.
We thus introduce the anchor-gated selection. Its goal is to select a compact domain-aware pool from $\mathcal{T}_{\mathrm{cand}}$ without mask annotations.
In particular, we use the original template set $\mathcal{T}_a$ as a conservative semantic anchor. During selection, each generated template $t_j\in\mathcal{T}_{\mathrm{gen}}$ is evaluated against the anchor set $\mathcal{T}_a$ from the following perspectives.

\noindent
\textbf{Entropy-based distribution measurement.}
To evaluate whether a template produces concentrated responses rather than diffuse activations, we adopt entropy as a measurement score. The local entropy measures whether the dense prediction is spatially confident, and the class-level entropy measures whether the image-level response is semantically concentrated.
Given the $j$-th template $t_j$ for example, we compute the global image-text activation $\pi_c(t_j)$ of category $c$ from the normalized global image feature ${v_{cls}}$ (image class token) and the text feature $e_{c,j}$, which is formulated as:
\begin{equation}
\label{eq:global_cos}
\pi_c(t_j)=\mathrm{cos}\left(v_{cls},e_{c,j}\right).
\end{equation}
We then stack $\pi_c(t_j)$ over $C$ categories and apply $\mathrm{softmax}$ operation to obtain the global distribution $\pi(t_j) \in \mathbb{R}^{C\times1}$. Besides, we also use the dense image-text activation derived through Eq.~(\ref{eq:raw_patch_text_similarity}) as the local distribution. The global and local entropy $H_{\mathrm{cls}}$ and $H_{\mathrm{pix}}$ of $t_j$ are calculated as:
\begin{align}
H_{\mathrm{pix}}(t_j)
&=-\frac{1}{N}\sum_{n=1}^{N}
p(t_j;n)\log p(t_j;n), \\
H_{\mathrm{cls}}(t_j)
&=- \pi(t_j)\log \pi(t_j),
\label{eq:selection_score}
\end{align}
where $H_{\mathrm{cls}}$ can help evaluate whether the image response is concentrated and $H_{\mathrm{pix}}$ can help evaluate the activation sharpness. We define the distribution measurement $R_H(t_j)$ as the sum of these two terms, further averaged across all categories, formulated as:
\begin{equation}
R_H(t_j) = \frac{1}{C}\sum_{c=1}^{C}\left(H_{\mathrm{pix}}(t_j)+H_{\mathrm{cls}}(t_j)\right).
\label{eq:selection_score_sum}
\end{equation}
In this way, a template is favored only when it consistently produces concentrated and sharp activations across the entire category set.

\noindent
\textbf{Divergence-based reliability measurement.}
However, the entropy-based distribution measurement fails to identify whether the generated template $t_j$ can activate the regions corresponding to the desired semantics. To explicitly evaluate semantic compatibility,  we use Jensen-Shannon (JS) divergence to compare the prediction distribution of the generated template $t_j$ with the semantic consensus induced by the anchor template set $\mathcal{T}_{a}$.
Recalling Eq.~(\ref{eq:template_set_logit}), the result distribution of the anchor template set is obtained by averaging over all templates. Then, the JS divergence is measured by:
\begin{equation}
\begin{aligned}
\label{eq:JS}
R_{\mathit{JS}}(t_j)
&=
\frac{1}{2}\operatorname{KL}\!\left(p(t_j) \,\|\, \frac{1}{2}(p(t_j) + P (\mathcal{T}_{a}))\right)
\\
&+
\frac{1}{2}\operatorname{KL}\!\left(P(\mathcal{T}_{a}) \,\|\, \frac{1}{2}(p(t_j) + P(\mathcal{T}_{a}))\right).
\end{aligned}
\end{equation}
The result is averaged to obtain a scalar score. A smaller $R_{JS}(t_j)$ indicates that the generated template $t_j$ can activate semantic regions that are more consistent with the anchor template consensus.

\noindent
\textbf{Template admission.}
For each generated template $t_j\in\mathcal{T}_{\mathrm{gen}}$, we aggregate the admission score over the unlabeled data split $\mathcal{D}$.
The per-image admission score $\theta_j(I)$ and admission threshold are formulated as:
\begin{align}
&\theta_j(I) = R_H(t_j;I)-\hat{R_H}(t_a;I) + \lambda_1 R_{\mathit{JS}}(t_j;I) \\
&\Delta_j =
\frac{1}{|\mathcal{D}|}\sum_{I\in\mathcal{D}}
\theta_j(I), \
W_j =
\frac{1}{|\mathcal{D}|}\sum_{I\in\mathcal{D}}
\mathbf{1}\!\left[\theta_j(I) < 0\right],
\label{eq:anchor_gate}
\end{align}
where $I$ denotes the image in $\mathcal{D}$, $\hat{R_H}(t_a;I)$ denotes the average result over templates in $\mathcal{T}_a$ of input image $I$,
$\lambda_1$ is a weighted factor. In this admission score, $\Delta_{j}$ measures the average improvement over the anchor, and $W_j$ measures how often the generated template outperforms the anchor one. A template is admitted only when $\Delta_j<0$ and $W_j>0.5$ and selected into the evolved template set $\mathcal{T}_{evo}$ (Template counts are reported in the Supplementary Material). This selection expands the original template set only with the generated ones that improve the image-text activations.

\begin{table*}[t]
\centering
\small
\setlength{\tabcolsep}{3.0pt}

\begin{tabular}{l|ccc|cccc|c}
\toprule
Methods & ACDC-19 & BDD-19 & Mapi-19 & ACDC-41 & BDD-41 & Mapi-30 & RoadWork-10 & Avg. \\
\midrule
\multicolumn{9}{l}{\textit{Training-based methods}} \\
CATSeg+AdvStyle-CS7~\cite{zhong2022adversarial} & 37.2 & 43.2 & 44.6 & 48.0 & 47.9 & 36.0 & 36.5 & 41.9 \\
CATSeg+AdvStyle-GTAV~\cite{zhong2022adversarial} & 38.2 & 43.8 & 51.1 & 49.2 & 54.2 & 39.1 & 34.3 & 44.3 \\
CATSeg+DGInStyle-CS7~\cite{jia2024dginstyle} & 42.5 & 49.8 & 49.4 & 46.1 & 53.7 & 36.8 & 36.0 & 44.9 \\
CATSeg+DGInStyle-GTAV~\cite{jia2024dginstyle} & 39.1 & 48.1 & 51.4 & 50.7 & 55.9 & 39.6 & 34.0 & 45.5 \\
S$^2$-Corr-CS7~\cite{ovdg} & 44.6 & 50.1 & 56.2 & 52.3 & 58.6 & 42.0 & 38.6 & 48.9 \\
S$^2$-Corr-GTAV~\cite{ovdg} & 40.4 & 48.6 & 54.5 & 51.3 & 56.4 & 42.4 & 36.7 & 47.2 \\
\midrule
\multicolumn{9}{l}{\textit{Training-free methods with single backbone}} \\
SCLIP$^*$~\cite{sclip} & 25.1 & 28.0 & 31.7 & 28.9 & 34.5 & 25.7 & 24.0 & 28.3 \\
ClearCLIP~\cite{clearclip} & 26.7 & 28.3 & 27.0 & 33.5 & 34.0 & 26.6 & 21.6 & 28.2 \\
NACLIP~\cite{naclip} & 33.3 & 35.3 & 41.0 & 36.9 & 43.1 & 33.6 & 26.2 & 35.6 \\
SFP~\cite{sfp} & 34.5 & 32.7 & 40.3 & 40.6 & 45.8 & 34.1 & 30.1 & 36.9 \\
SC-CLIP~\cite{scclip} & 33.2 & 35.8 & 40.8 & 40.6 & 44.0 & 33.1 & 29.9 & 36.8 \\
VIP$^*$~\cite{zhu2026vip} & 43.2 & 43.4 & 48.8 & 47.6 & 48.4 & 40.1 & 31.9 & 43.3 \\
\midrule
\multicolumn{9}{l}{\textit{Training-free methods with extra backbones}} \\
ProxyCLIP$^*$~\cite{proxyclip} & 31.7 & 34.0 & 38.5 & 39.7 & 46.5 & 33.5 & 31.1 & 36.4 \\
Trident~\cite{trident} & 33.3 & 34.9 & 39.5 & 44.5 & 49.7 & 33.3 & 32.7 & 38.3 \\
CLIPer~\cite{cliper} & 31.2 & 36.0 & 39.7 & 43.7 & 49.0 & 33.0 & 30.7 & 37.6 \\
\midrule \midrule
\multicolumn{9}{l}{\textit{Transductive evaluation}} \\
Baseline: \texttt{dino.txt} ($\mathcal{T}_a$) & 32.7 & 33.5 & 34.6 & 47.2 & 49.8 & 34.6 & 29.9 & 37.5 \\
\rowcolor{gray!10}
\TEA (Ours) & \textbf{50.0} & \textbf{47.1} & \textbf{54.9} & \textbf{53.1} & \textbf{55.9} & \textbf{44.8} & \textbf{35.4} & \textbf{48.7} \\
\bottomrule
\end{tabular}
\caption{Quantitative comparison on OVDG-SS benchmarks. The best training-free results are shown in \textbf{bold}. Methods marked with $^*$ are reimplemented using the original model weights.}\label{tab:main_results}
\end{table*}

\subsection{Adaptive-weighted Allocation}
\label{subsec:adaptive_template_allocation}

After selection, the evolved template pool $\mathcal{T}_{evo}$ provides a compact set of domain-aware prompts. A direct way is to uniformly average the text embeddings of all evolved templates. However, this treats each template as equally reliable for all visual contexts, yet different visual contexts match each template to different degrees.
We therefore treat the template aggregation as a soft allocation problem and propose adaptive-weighted allocation for template aggregation.

For an input image $I$, we reuse the image-text similarity derived from the evolved templates $\mathcal{T}_{evo}$. The class dimension is omitted for clarity, and the patch-template relation matrix is formulated as $S \in \mathbb{R}^{N \times K}$ after the $\mathrm{softmax}$ normalization.
To measure the quality of each template, a naive solution is to rank the quality of each template's similarity. Nevertheless, it does not model the competition among templates over patches.
The template quality should be estimated by a patch-template relation, so that each template is measured relative to the visual evidence from other templates. To this end, we use $\operatorname{Sinkhorn}$ iterations~\cite{cuturi2013sinkhorn} that alternate between patch-side and template-side normalizations to regularize the template relations. It's formulated as:
\begin{equation}
G=\operatorname{Sinkhorn}(S),\quad
G\in\mathbb{R}_{+}^{N\times K}.
\label{eq:adaptive_uot}
\end{equation}
The iteration step of $\operatorname{Sinkhorn}$ is set to 4. Consequently, $G$ provides a balanced patch-template relation map.

Then, we compute $m_{k}=\sum_{n=1}^{N}G_{n,k}$ to measure how much visual evidence is allocated to template $t_k$. The reliability of each template is summarized as:
\begin{equation}
r_{k}
=
\frac{
\sum_{n=1}^{N}
G_{n,k}S_{n,k}
}{
m_{k}+\epsilon
},
\label{eq:adaptive_mass_response}
\end{equation}
where $r_{k}$ measures the average response on the patches softly matched to this template, and $\epsilon$ is set to $10^{-8}$ to prevent division by zero. Thus, a reliable template is supported by sufficient visual cues, rather than only producing an isolated high activation.
We convert these two quantities into allocation weights, formulated as:
\begin{equation}
\alpha_{k}
=
\operatorname{softmax}
\left(
\frac{
r_{k}
+
\lambda_2\log(m_{k})
}{
\lambda_{\alpha}
}
\right),
\label{eq:adaptive_weight}
\end{equation}
where $\lambda_2$ is a balancing coefficient and $\lambda_{\alpha}$ controls the allocation sharpness. Finally, the prediction is calculated as:
\begin{equation}
\begin{aligned}
P(\mathcal{T}_{evo})&=\sum_{k=1}^{K}\alpha_{k}\left(\mathrm{cos}\left(\mathcal{V},e_{k}\right)\right).
\end{aligned}
\label{eq:adaptive_text_proto}
\end{equation}
The final segmentation result is obtained according to Eq.~(\ref{eq:seg}) after the $\mathrm{softmax}$ operation on the class dimension. This allocation adaptively reweights various image-text activation logits to suppress noisy template responses under domain shifts. Since all text embeddings are encoded only once, the inference only operates on pre-computed embeddings and introduces no substantial additional computational overhead.

\section{Experiments}
\label{sec:experiments}

\subsection{Experimental Setup}
\label{subsec:experimental_setup}
\noindent
\textbf{Benchmarks.}
We evaluate our \TEA on seven OVDG-SS benchmarks. ACDC-19~\cite{sakaridis2021acdc}, BDD-19~\cite{yu2020bdd100k} and Mapi-19~\cite{neuhold2017mapillary} follow the Cityscapes-vocabulary categories~\cite{cityscapes,liao2026saki}. Mapi-30, RoadWork-10~\cite{ghosh2025roadwork} and the 41-category variants ACDC-41 and BDD-41 introduce extra open-vocabulary categories~\cite{ovdg}. The experiments include both inductive and transductive settings for comprehensive evaluation.

\noindent
\textbf{Evaluation metric.}
We report the mean Intersection-over-Union (mIoU) on all benchmarks. All results are directly obtained without any post-processing operations, including PAMR~\cite{pamr} and DenseCRF~\cite{crf}, for a fair comparison.

\noindent
\textbf{Implementation details.}
A frozen \texttt{dino.txt}~\cite{dinotxt} equipped with DINOv3~\cite{dinov3} is used as our backbone. The anchor template set $\mathcal{T}_a$ follows previous work~\cite{ovdg}. We query GPT-5.5 xhigh to generate new templates $\mathcal{T}_{\mathrm{gen}}$.
$\lambda_1$, $\lambda_2$ and $\lambda_\alpha$ are set to $0.5$, $0.5$ and $1.5$.
All experiments are conducted using one NVIDIA 4090 GPU. For transductive evaluation, we conduct template evolution on Cityscapes-vocabulary benchmarks and then evaluate on corresponding open-vocabulary ones (\eg, ACDC-19 $\rightarrow$ ACDC-41). For inductive evaluation, we conduct template evolution on one domain benchmark and evaluate on all other domains (\eg, ACDC-19 $\rightarrow$ BDD-19, Mapi-30, etc.).

\begin{figure*}[!ht]
  \centering
  \includegraphics[width=0.97\textwidth]{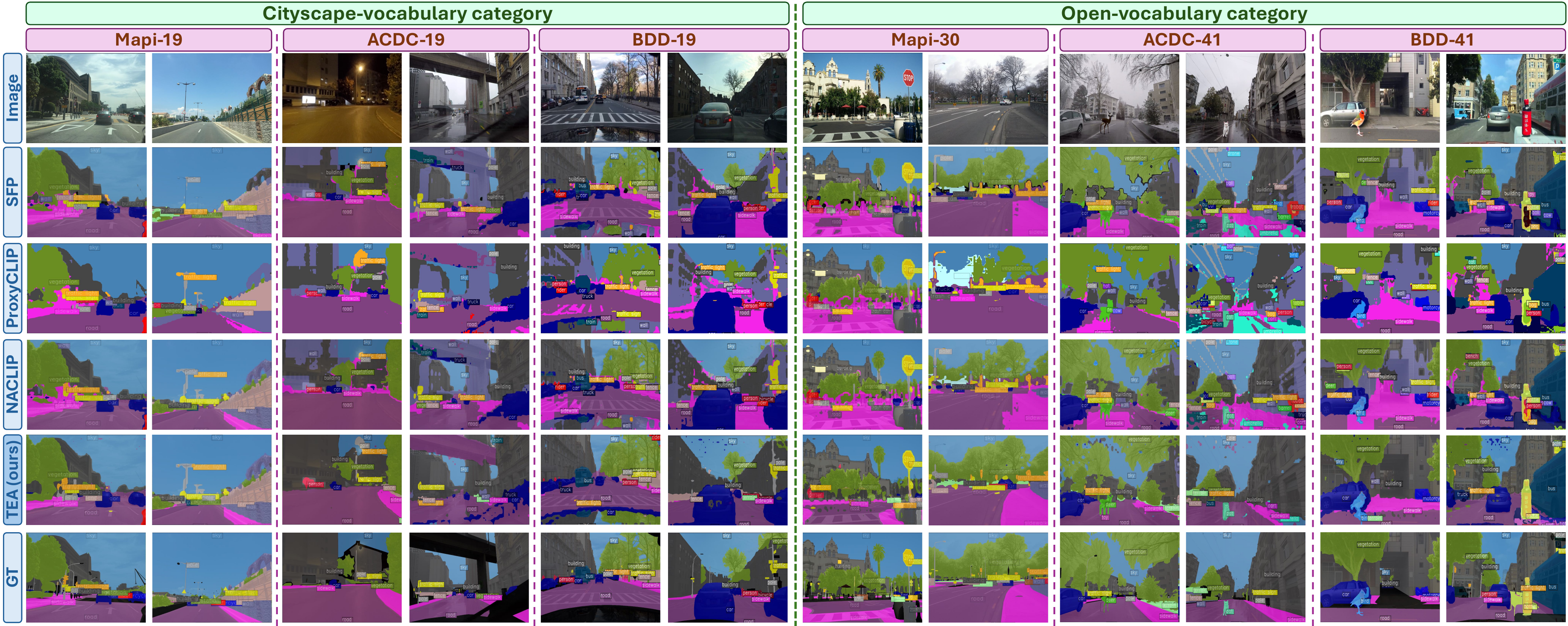}
  \caption{Visual comparison on various domain-shift benchmarks with urban scenes, which are divided into Cityscapes-vocabulary and open-vocabulary settings for comprehensive evaluation.}
  \label{fig:main_res}
\end{figure*}

\subsection{Comparison to State-of-the-Art Methods}
\label{subsec:comparison_sota}

\noindent
\textbf{Compared methods.}
We compare \TEA with training-free OVSS methods, including CLIP-based methods: ClearCLIP~\cite{clearclip}, ProxyCLIP~\cite{proxyclip}, SC-CLIP~\cite{scclip}, Trident~\cite{trident}, CLIPer~\cite{cliper}, and DINO-based method VIP~\cite{zhu2026vip}. We also include training-based methods S$^2$-Corr~\cite{ovdg} and other CATSeg-based variants~\cite{cho2024cat,zhong2022adversarial,jia2024dginstyle}. Since these methods rely on source-domain mask supervision, they are not directly comparable to our \TEA.

\noindent
\textbf{Quantitative comparisons.}
Table~\ref{tab:main_results} reports the main comparison. \TEA achieves new training-free SOTA results on all seven benchmarks with an average mIoU of 48.7\%. Compared with the recent training-free CLIP-based SOTA method Trident~\cite{trident} that relies on additional visual foundation models, \TEA improves the average mIoU by 10.4\%. The DINO-based SOTA method VIP~\cite{zhu2026vip} exhibits superior performance to CLIP-based methods because the DINO backbone provides a stable visual representation. Our \TEA further surpasses VIP by an average mIoU of 5.4\% by introducing an evolved template set that expands domain coverage.
Moreover, compared with training-based methods, \TEA is competitive and surpasses the recent SOTA S$^2$-Corr by 5.4\%, 0.8\%, and 2.4\% mIoU on ACDC-19, ACDC-41, and Mapi-30, respectively.

\noindent
\textbf{Inductive evaluation.}
Table~\ref{tab:inductive_results} shows how templates evolved on one source dataset transfer to other datasets.
We average mIoU equally across the two class vocabularies for ACDC, BDD, Mapi, and RoadWork-10.
Relative to the transductive results, the ACDC templates trail by 0.2\% mIoU on BDD and 0.1\% mIoU on Mapi.
These small gaps indicate that the evolved templates can transfer across domains.

\begin{table}[t]
\centering
\small
\setlength{\tabcolsep}{3.6pt}
\begin{tabular}{lcccc}
\toprule
Template source & ACDC & BDD & Mapi & RoadWork-10 \\
\midrule
ACDC-19 & $-$ & 51.3 & 49.7 & 35.2 \\
BDD-19 & 51.0 & $-$ & 49.5 & 34.6 \\
Mapi-19 & 51.3 & 51.2 & $-$ & 35.0 \\
\bottomrule
\end{tabular}
\caption{Inductive evaluation using cross-dataset templates.}
\label{tab:inductive_results}
\end{table}

\noindent
\textbf{Qualitative comparisons.}
As shown in Figure~\ref{fig:main_res}, existing methods often produce fragmented target regions under complex urban contexts with domain shifts. Prior single-backbone methods, including SFP~\cite{sfp} and NACLIP~\cite{naclip}, are prone to semantic distortion and segment inaccurate regions. Although ProxyCLIP~\cite{proxyclip} introduces a VFM~\cite{dinov2} to enhance feature affinity, it also misidentifies some similar concepts, such as `building' and `wall'.
In contrast, our \TEA yields more complete segmentation results with fewer false predictions. These results indicate that the anchor-gated selection provides richer domain-aware text queries, while the adaptive-weighted allocation suppresses query noise that interferes with the input image.

\subsection{Diagnostic Experiment}
\label{subsec:diagnostic_experiment}
We evaluate \TEA on diverse conditional domain shifts and assess the effectiveness of each proposed component. More results about the choice of LLM and the robustness of hyperparameters are provided in the Supplementary Material.
\begin{table}[!htbp]
\centering
\small
\setlength{\tabcolsep}{3.2pt}
\begin{tabular}{lcccc}
\toprule
Methods & Fog & Night & Rain & Snow \\
\midrule
SCLIP~\cite{sclip} & 33.5 & 22.1 & 31.6 & 32.0 \\
ClearCLIP~\cite{clearclip} & 32.9 & 20.9 & 30.1 & 30.8 \\
ProxyCLIP~\cite{proxyclip} & 36.4 & 24.5 & 34.8 & 35.4 \\
SFP~\cite{sfp} & 38.9 & 25.6 & 36.8 & 37.2 \\
SC-CLIP~\cite{scclip} & 39.1 & 25.1 & 37.0 & 36.8 \\
\midrule
Baseline: \texttt{dino.txt} & 35.4 & 25.8 & 34.9 & 35.2 \\
\rowcolor{gray!10}
\textbf{\TEA (Ours)} & \textbf{51.7} & \textbf{38.5} & \textbf{52.5} & \textbf{51.9} \\
\bottomrule
\end{tabular}
\caption{Per-condition results on ACDC validation subsets.}\label{tab:acdc_domain_results}
\end{table}

\noindent
\textbf{Per-condition analysis.}
Table~\ref{tab:acdc_domain_results} compares \TEA with other methods under fog, night, rain, and snow conditions of ACDC benchmark. The \texttt{dino.txt} baseline using static templates shows limited performance, especially at night, with only $25.8\%$ mIoU. In contrast, compared with prior methods in each condition, \TEA improves by $12.6\%$, $12.7\%$, $15.5\%$, and $14.7\%$ mIoU, respectively. These results indicate that evolved templates are consistently robust across distinct shifts.

\noindent
\textbf{Key component analysis.}
Table~\ref{tab:component_ablation} isolates the contribution of each \TEA stage. In particular, LLM-based template generation consistently improves all three datasets, raising mIoU by $+0.7\%,+1.1\%$, and $+2.3\%$, respectively. Anchor-gated selection removes unreliable generated templates, which contributes the largest gain ($+13.0\%$ on ACDC-19), and adaptive-weighted allocation adds a further gain of $+3.6\%$. The full framework improves three datasets by an average of $11.2\%$ mIoU, showing that template evolution and allocation both contribute to domain coverage expansion.

\begin{table}[t]
\centering
\small
\setlength{\tabcolsep}{3.6pt}
\begin{tabular}{lccc}
\toprule
Variant & ACDC-19 & BDD-41 & Mapi-30 \\
\midrule
Baseline: \texttt{dino.txt} ($\mathcal{T}_a$) & 32.7 & 49.8 & 34.6 \\
+ template generation & 33.4 & 50.9 & 36.9 \\
+ anchor-gated selection & 46.4 & 54.0 & 41.6 \\
+ adaptive-weighted allocation & \textbf{50.0} & \textbf{55.9} & \textbf{44.8} \\
\bottomrule
\end{tabular}
\caption{Component ablation of TEA. All variants use the same frozen \texttt{dino.txt} backbone.}\label{tab:component_ablation}
\end{table}

\section{Conclusion}
In this work, we identify limited text templates as the key obstacle for OVDG-SS, rather than the robust visual features derived from VFMs. To this end, we propose a \textcolor{oursgreen}{\textit{\textbf{T}}}emplate \textcolor{oursgreen}{\textit{\textbf{E}}}volution-and-\textcolor{oursgreen}{\textit{\textbf{A}}}llocation  (\TEA) framework to address this bottleneck by enriching the text prompts with LLM-generated templates, anchor-gated selection, and adaptive-weighted allocation.
Experiments across multiple benchmarks show that \TEA consistently improves the image-text dense alignment for OVDG-SS and surpasses existing methods. Our method can generalize to different open-vocabulary dense prediction methods as a plug-in strategy to significantly improve performance.

\section*{Acknowledgments}
This work was supported by the National Natural Science Foundation of China (No. 62301451, 62471405, 62331003); Jiangsu Young Elite Scientists Development Program (JSTJ-2026-876); Suzhou Young Elite Scientists Development Program (SZTJ-2026-A114); Basic Research Program of Jiangsu (BK20241814).

\bibliography{aaai2027}

\clearpage
\appendix
\setcounter{secnumdepth}{2}
\section*{Supplementary Material}

This supplementary material is divided into several sections, each giving extra information and details.

\section{Detailed Experimental Setups}

\noindent
\subsection{Main experiment}
The original \texttt{dino.txt}~\cite{dinotxt} adopts DINOv2~\cite{dinov2} as its visual backbone, whereas its latest release replaces DINOv2 with DINOv3~\cite{dinov3}. In this work, we follow the latest version for optimal performance. To maintain consistency with prior evaluation protocols, we follow the data processing settings used in previous studies~\cite{sclip,naclip,fsa,cdamclip}. Specifically, each input image is resized by fixing its shorter side to 560 pixels. We then perform sliding-window inference with a window size of 336 and a stride of 112. During class logit aggregation, we additionally include the maps produced by each class name to preserve stable category semantics.
For the selection/allocation hyperparameters, we empirically set both $\lambda_1$ and $\lambda_2$ to $0.5$. The temperature parameter $\lambda_\alpha$ is set to $1.5$. The scores are all computed with the \texttt{MMSegmentation} evaluation pipeline.

\subsection{Prompting the language model}
A key component of our method is leveraging an LLM to generate diverse text templates that expand domain coverage. Our goal is to obtain reusable template functions that can be instantiated with arbitrary category names. The query format is as follows:
\begin{tcolorbox}[
    enhanced,
    breakable,
    colback=oursgreen!5,
    colframe=oursgreen!5,
    boxrule=0pt,
    arc=0mm,
    left=4pt,
    right=4pt,
    top=3pt,
    bottom=3pt,
    borderline north={0.6pt}{0pt}{oursgreen},
    borderline south={0.6pt}{0pt}{oursgreen}
]
\textcolor{oursgreen}{\textbf{\texttt{Query:}}}
Generate 20 image-caption-style textual context sentences
for urban-style scenes with \{category\}, covering
concrete visual variants under various domain shifts.
\end{tcolorbox}

In practice, we explicitly include urban-scene and domain-shift descriptors in the prompt. This encourages the LLMs to produce templates that better match the visual contexts commonly observed in urban OVDG-SS benchmarks.

We also report statistics on the number of evolved templates. Specifically, the evolved template pools contain 12, 13, 11, and 12 templates for ACDC-19, BDD-19, Mapi-19, and RoadWork-10, respectively. For the open-vocabulary benchmarks, \textit{i.e.}, ACDC-41, BDD-41, and Mapi-30, we reuse the evolved template pools from their corresponding Cityscapes-vocabulary benchmarks, \textit{i.e.}, ACDC-19, BDD-19, and Mapi-19, respectively.

\begin{table}[!htbp]
\centering
\small
\setlength{\tabcolsep}{1.0pt}
\begin{tabular}{lcccc}
\toprule
 & ACDC-19 & BDD-19 & Mapi-19 & RoadWork-10 \\
\midrule
Generated templates & 20 & 20 & 20 & 20 \\
Evolved templates & 12 & 13 & 11 & 12 \\
Fraction & 60\% & 65\% & 55\% & 60\% \\
\bottomrule
\end{tabular}
\caption{Statistics of generated and evolved templates.}
\label{tab:appendix_template_pool_statistics}
\end{table}

The generated templates are then instantiated with each category name $\{\texttt{c}\}$ to obtain the final text queries. We deliberately request image-caption-style templates rather than long descriptive sentences, since dense patch-level matching benefits from short and visually grounded textual anchors. Overly detailed descriptions may introduce noisy contextual cues, degrading OVSS performance. Although more sophisticated prompt engineering may further improve the generated template pool, this simple formulation is sufficient to provide diverse and domain-aware textual guidance for our template selection and allocation pipeline.

\section{Discussions}

\subsection{Is a more-detailed template better for dense prediction?}
During template selection, we observe a counter-intuitive phenomenon: several LLM-generated templates that appear highly compatible with the target domain from a human perspective are consistently rejected by our template selection. Although these templates explicitly describe domain-specific visual contexts (\textit{e.g.}, \textit{Night} or \textit{Snow}), they often produce noisier image-text activation maps than clear templates, leading to inferior semantic localization.

\begin{figure*}[!ht]
  \centering
  \includegraphics[width=0.95\textwidth]{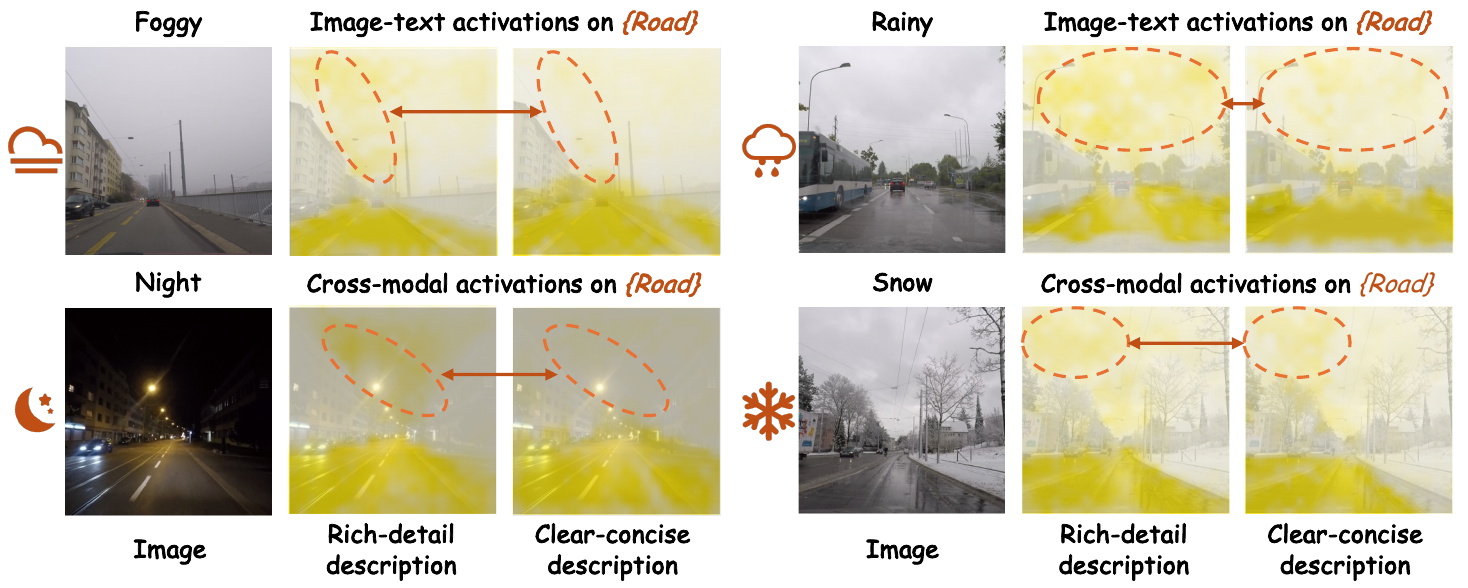}
  \caption{Image-text activation comparisons between the rich-detailed text template and the clear-concise template.}
  \label{fig:descr}
\end{figure*}

We define these templates as the `rich-detail description'. The image-text activation results between these detailed and the evolved clear templates are shown in Figure~\ref{fig:descr}. It is observed that overly descriptive prompts can introduce noisy activations in image-text matching. Specifically, under various conditional domain shifts, the rich-detailed text templates (\textit{e.g.}, `a scene of \{\texttt{c}\} on an urban street at night with wet asphalt in a driving environment.') tend to activate irrelevant regions such as `\textit{sky}'. In contrast, the clearly concise template (\textit{e.g.}, `\{\texttt{c}\} in night city.') can activate the accurate semantic regions `\textit{road}', as illustrated in the orange parts.
This observation is consistent with recent findings in zero-shot remote sensing~\cite{baltzi2026beyond} and LLM-based prompt generation~\cite{huang2026llm2clip}, where semantically richer descriptions do not always improve downstream performance and even make the text embedding space less stable.
One possible reason is that dual-tower VLM text encoders have limited ability to preserve all details in long prompts, and the encoded representation can be dominated by the leading sentence, while fine-grained descriptions contribute weakly and introduce noisy contexts. Therefore, for dense prediction, the key is to keep text anchors concise and compatible with image regions rather than overly detailed.

\subsection{Is the anchor set reliable for template selection?}
The reliability of the anchor set is \emph{semantic consistency} rather than optimal performance, since it serves only as a semantic reference for measuring candidate templates. We construct $\mathcal{T}_a$ using the generic templates from previous work~\cite{ovdg}, which describe broad visual contexts (\textit{e.g.}, ``a photo of \{\texttt{c}\} in different environments'' or ``a scene of \{\texttt{c}\} in an outdoor scene''). These prompts are intentionally generic to consistently preserve the canonical semantics of each category across different domains. Therefore, averaging their responses provides a stable semantic consensus that is considerably less sensitive to the bias of any individual prompt, making it an appropriate reference for evaluating the semantic consistency of LLM-generated templates.

\paragraph{Limitation Discussions.}
Under extremely challenging domain conditions, such as severe \textit{Night} scenes, the visual context itself becomes highly ambiguous due to extremely low contrast, where categories such as `\emph{road}' and `\emph{sky}' may exhibit indistinguishable appearances for the anchor templates.
Nevertheless, our template evolution and allocation consistently improve image-text alignment and achieve superior OVDG-SS performance across diverse benchmarks and domain conditions. This means that despite the limitations, such extreme cases have only a limited influence on the overall performance.

\section{Extra Experimental Results}

\subsection{Measurement of inference cost}
In practice, the template selection process has already computed cross-modal similarity maps between visual features and cached text embeddings. Therefore, the allocation maps and final predictions can be derived directly from these precomputed similarities, without requiring an additional model forward pass. Such a cache-style operation substantially reduces the actual inference overhead, and we report the inference cost under this implementation to reflect the practical deployment of our method.
As shown in Tab.~\ref{tab:appendix_inference_cost}, \TEA incurs a peak GPU memory usage of $2058$ MB and an average runtime of $400$ ms/image. Its memory consumption and runtime are comparable to other CLIP-based methods~\cite{scclip,sclip,sfp} while remaining dramatically lower than Trident~\cite{trident}, which requires extra VFMs, including SAM~\cite{sam} and DINO~\cite{dino}. These results indicate that our method introduces only a modest inference overhead in practice.

\begin{table}[!htbp]
\centering
\small
\setlength{\tabcolsep}{1.5pt}
\begin{tabular}{lcc}
\toprule
Method & Mem. (MB) & Runtime (ms) \\
\midrule
SC-CLIP~\cite{scclip} & 2034 & 360 \\
SCLIP~\cite{sclip} & 1962 & 200 \\
ProxyCLIP~\cite{proxyclip} & 2136 & 313 \\
Trident~\cite{trident} & 10365 & 1156 \\
\TEA (Ours) & 2058 & 400 \\
\bottomrule
\end{tabular}
\caption{Inference cost comparison. Mem. denotes the peak GPU memory usage, and Runtime denotes the average inference time per image. All results are computed on the ACDC-19 dataset~\cite{sakaridis2021acdc}.}
\label{tab:appendix_inference_cost}
\end{table}

\subsection{Generalization ability of our method}
To evaluate whether the templates generated by \TEA can transfer beyond the \texttt{dino.txt} pipeline, we apply the same selected templates to recent CLIP-based methods. For each method, we treat our \TEA as a plug-and-play strategy, replacing the original text templates with our selected ones while keeping other processing steps unchanged. This setting isolates the effect of text-side template transfer and evaluates whether our templates can improve different methods.

Tab.~\ref{tab:appendix_template_generalization} demonstrates that the benefit of \TEA is not confined to the original \texttt{dino.txt} pipeline. For MaskCLIP~\cite{maskclip} \TEA improves on all seven benchmarks by up to 4.1\% mIoU. The gains are particularly strong for SCLIP~\cite{sclip} and NACLIP~\cite{naclip}, which obtain average improvements of 3.5\% and 3.4\% mIoU. Concretely, SCLIP achieves the largest gain of 7.2\% on ACDC-41, and NACLIP gains 5.8 points on the same benchmark. \TEA also improves ProxyCLIP~\cite{proxyclip} on six benchmarks, including a 3.5\% mIoU gain on ACDC-19, and improves Trident~\cite{trident} on all seven benchmarks. These consistent gains across methods of different strengths show that the evolved templates capture transferable priors and provide a practical plug-in strategy for improving dense image-text alignment.

\begin{table*}[t]
    \definecolor{tocred}{HTML}{E74D3B}
    \definecolor{tocgreen}{HTML}{3C8D5A}
    \centering
    \small
    \setlength{\tabcolsep}{4.0pt}
    \renewcommand\arraystretch{1.1}
    \begin{tabular}{lccccccc}
    \toprule
    Method & ACDC-19 & BDD-19 & Mapi-19 & ACDC-41 & BDD-41 & Mapi-30 & RoadWork-10 \\
    \midrule
    CLIP~\cite{clip} & 6.6 & 8.0 & 8.6 & 5.0 & 8.1 & 7.5 & 9.1 \\
    \rowcolor{gray!10}  \quad + Ours & 8.1{\tiny\color{tocred}$\uparrow$1.5} & 7.8{\tiny\color{tocgreen}$\downarrow$0.2} & 9.1{\tiny\color{tocred}$\uparrow$0.5} & 5.6{\tiny\color{tocred}$\uparrow$0.6} & 8.2{\tiny\color{tocred}$\uparrow$0.1} & 7.4{\tiny\color{tocgreen}$\downarrow$0.1} & 9.9{\tiny\color{tocred}$\uparrow$0.8} \\
    \midrule
    MaskCLIP~\cite{maskclip} & 21.2 & 24.1 & 27.6 & 23.6 & 30.1 & 22.0 & 22.5 \\
    \rowcolor{gray!10}  \quad + Ours & 24.1{\tiny\color{tocred}$\uparrow$2.9} & 25.5{\tiny\color{tocred}$\uparrow$1.4} & 29.5{\tiny\color{tocred}$\uparrow$1.9} & 27.7{\tiny\color{tocred}$\uparrow$4.1} & 32.0{\tiny\color{tocred}$\uparrow$1.9} & 22.2{\tiny\color{tocred}$\uparrow$0.2} & 26.5{\tiny\color{tocred}$\uparrow$4.0} \\
    \midrule
    SCLIP~\cite{sclip} & 25.1 & 28.0 & 31.7 & 28.9  & 34.5  & 25.7  &  24.0   \\
    \rowcolor{gray!10}  \quad + Ours & 29.0{\tiny\color{tocred}$\uparrow$3.9} & 29.9{\tiny\color{tocred}$\uparrow$1.9} & 34.8{\tiny\color{tocred}$\uparrow$3.1} & 36.1{\tiny\color{tocred}$\uparrow$7.2} & 40.5{\tiny\color{tocred}$\uparrow$6.0} & 27.7{\tiny\color{tocred}$\uparrow$2.0} & 24.6{\tiny\color{tocred}$\uparrow$0.6} \\
    \midrule
    NACLIP~\cite{naclip} & 33.3 & 35.3 & 41.0 & 36.9 & 43.1 & 33.6 & 26.2 \\
    \rowcolor{gray!10}  \quad + Ours & 35.7{\tiny\color{tocred}$\uparrow$2.4} & 37.9{\tiny\color{tocred}$\uparrow$2.6} & 43.1{\tiny\color{tocred}$\uparrow$2.1} & 42.7{\tiny\color{tocred}$\uparrow$5.8} & 47.5{\tiny\color{tocred}$\uparrow$4.4} & 35.7{\tiny\color{tocred}$\uparrow$2.1} & 30.6{\tiny\color{tocred}$\uparrow$4.4} \\
    \midrule
    ProxyCLIP~\cite{proxyclip} & 31.7 & 34.0 & 38.5 & 39.7 & 46.5 & 33.5 & 31.1 \\
    \rowcolor{gray!10}  \quad + Ours & 35.2{\tiny\color{tocred}$\uparrow$3.5} & 35.4{\tiny\color{tocred}$\uparrow$1.4} & 40.4{\tiny\color{tocred}$\uparrow$1.9} & 41.4{\tiny\color{tocred}$\uparrow$1.7} & 43.8{\tiny\color{tocgreen}$\downarrow$2.7} & 33.6{\tiny\color{tocred}$\uparrow$0.1} & 31.8{\tiny\color{tocred}$\uparrow$0.7} \\
    \midrule
    Trident~\cite{trident} & 33.3 & 34.9 & 39.5 & 44.5 & 49.7 & 33.3 & 32.7 \\
    \rowcolor{gray!10}  \quad + Ours & 34.2{\tiny\color{tocred}$\uparrow$0.9} & 36.9{\tiny\color{tocred}$\uparrow$2.0} & 40.7{\tiny\color{tocred}$\uparrow$1.2} & 47.6{\tiny\color{tocred}$\uparrow$3.1} & 52.2{\tiny\color{tocred}$\uparrow$2.5} & 34.0{\tiny\color{tocred}$\uparrow$0.7} & 33.1{\tiny\color{tocred}$\uparrow$0.4} \\
    \bottomrule
\end{tabular}
    \caption{Generalization of our generated templates to CLIP-based training-free OVSS methods. Each baseline is evaluated with its original templates and with our generated templates, while all other inference settings are kept unchanged.}
    \label{tab:appendix_template_generalization}
\end{table*}

\begin{table*}[t]
\centering
\small
\setlength{\tabcolsep}{6.0pt}
\begin{tabular}{lccccccc}
\toprule
Template generator & ACDC-19 & BDD-19 & Mapi-19 & ACDC-41 & BDD-41 & Mapi-30 & RoadWork-10 \\
\midrule
GPT-5.4 Medium & 49.6 & 46.5 & 53.2 & \textbf{53.3} & 55.4 & 44.3 & 34.6 \\
DeepSeek-v4 & 49.7 & 47.0 & 53.8 & 53.1 & 55.2 & 44.4 & 35.1  \\
Gemini-3.1 pro & \textbf{50.1} & 46.1 & 53.5 & 52.9 & 54.7 & 43.2 & 35.3  \\
Qwen-2.5-7B & 49.3 & 46.8 & 53.5 & 52.9 & 54.1 & 43.5 & 34.9  \\
Llama-3-8B & 49.6 & 46.1 & 53.0 & 52.7 & 54.3 & 43.8 & 35.0  \\
\midrule
GPT-5.5 xhigh (default) & 50.0 & \textbf{47.1} & \textbf{54.9} & 53.1 & \textbf{55.9} & \textbf{44.8} & \textbf{35.4}  \\
\bottomrule
\end{tabular}
\caption{Effect of different LLMs for template generation under the same \TEA pipeline. All rows use the same selection, allocation, and inference settings; only the LLM used to generate candidate templates is changed.}
\label{tab:appendix_llm_template_generation}
\end{table*}

\subsection{Spatial coherence evaluation}
To further evaluate whether the visual branch still limits OVDG-SS, we measure the patch-level spatial coherence of different visual representations using ROC-AUC analysis. Following the standard protocol, we sample image patches from the Cityscapes~\cite{cityscapes} and ADE20K~\cite{ade} datasets and construct patch pairs. A pair is labeled as positive if the two patches belong to the same semantic category, and negative otherwise. For each pair, we compute the cosine similarity between the corresponding patch embeddings as the decision score. By sweeping a threshold over this score, we obtain the ROC curve, which plots the true positive rate against the false positive rate under all possible thresholds. The area under this curve summarizes the ranking quality of the representation across thresholds and, equivalently, can be interpreted as the probability that a randomly chosen positive pair receives a higher similarity score than a randomly chosen negative pair. This metric is suitable for evaluating semantic coherence because a semantically coherent visual representation should cluster patches from the same category in feature space while separating patches from different categories. Therefore, a higher ROC-AUC indicates that the visual feature space is more semantically consistent.

We compare the original \texttt{dino.txt}~\cite{dinotxt} with its attention-corrected version. The ROC curves show that the original \texttt{dino.txt} suffers from severe semantic incoherence in its dense visual features. Although the DINOv3 backbone itself achieves strong ROC performance, the global image-text pretraining of \texttt{dino.txt} allows a simple two-layer vision head to substantially affect the well-structured spatial representations. However, we surprisingly find that attention correction significantly improves the visual features of \texttt{dino.txt}, even surpassing the performance of the original DINOv3 backbone. This result supports our core observation: once the visual branch is equipped with attention correction derived from its DINO-style backbone, the remaining bottleneck in OVDG-SS mainly lies in insufficient text anchors and unstable cross-modal matching, rather than incomplete visual features.

\begin{figure*}[!htbp]
  \centering
  \includegraphics[width=0.98\textwidth]{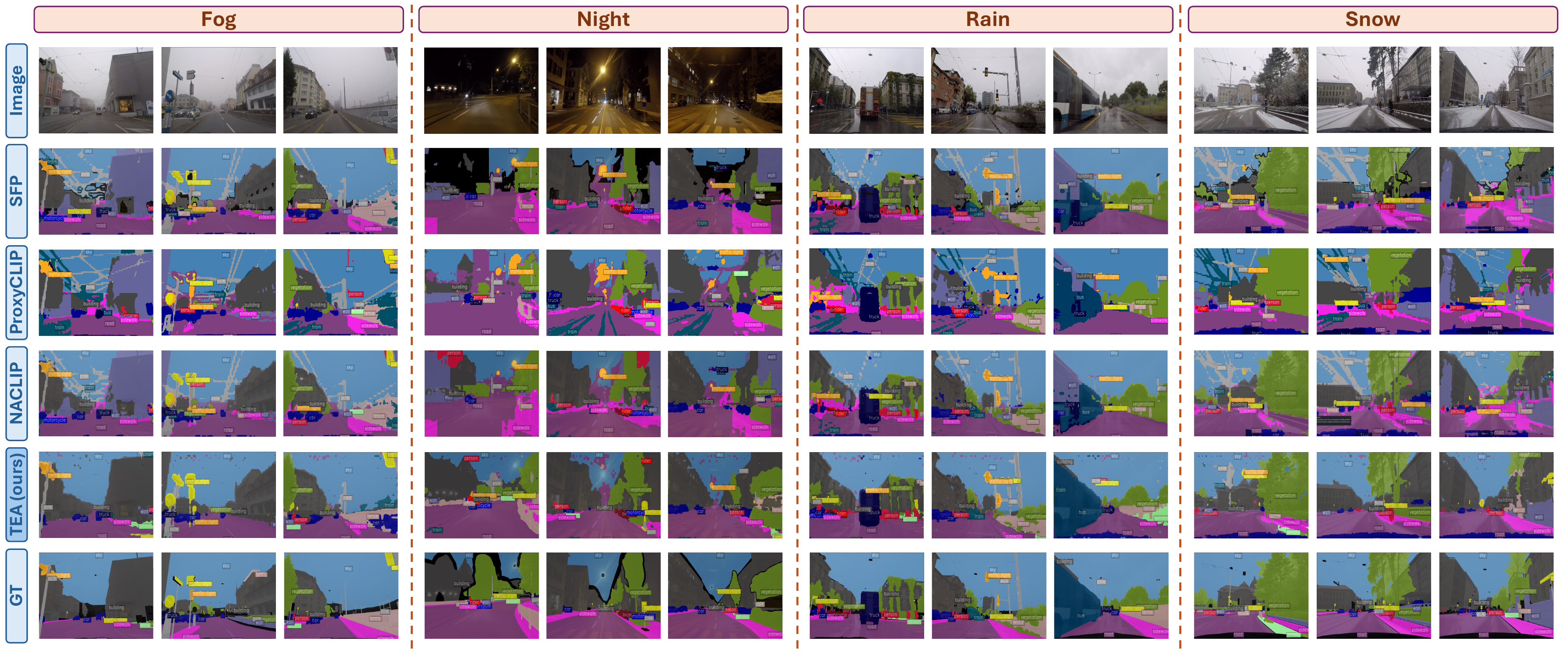}
  \caption{More qualitative comparisons on the ACDC benchmark with various conditional domain shifts.}
  \label{fig:segvis}
\end{figure*}
\subsection{More detailed ablation study}
\paragraph{Various LLMs for template generation.}
We further analyze how different LLMs affect the final performance of \TEA. In this experiment, we keep the whole \TEA pipeline unchanged. The only variable is the LLM model used to generate the candidate templates. The GPT-5.5 xhigh row corresponds to the default generator used in the main experiment. As shown in Tab.~\ref{tab:appendix_llm_template_generation}, the final performance is highly consistent across different LLMs, with only minor fluctuations. Although GPT-5.5 xhigh achieves the best overall results, its advantage over the other generators is marginal. This observation suggests that \TEA is insensitive to the specific choice of LLM.
One reason is that template generation in \TEA is a relatively simple task. The LLM is only required to generate short templates conditioned on a category placeholder, rather than perform complex reasoning. Such a task is already well within the capability of modern LLMs, so the quality gap between generators is small. As a result, the overall effectiveness of \TEA mainly stems from the subsequent template selection and adaptive allocation pipeline.

\begin{figure}[!ht]
  \centering
  \includegraphics[width=0.48\textwidth]{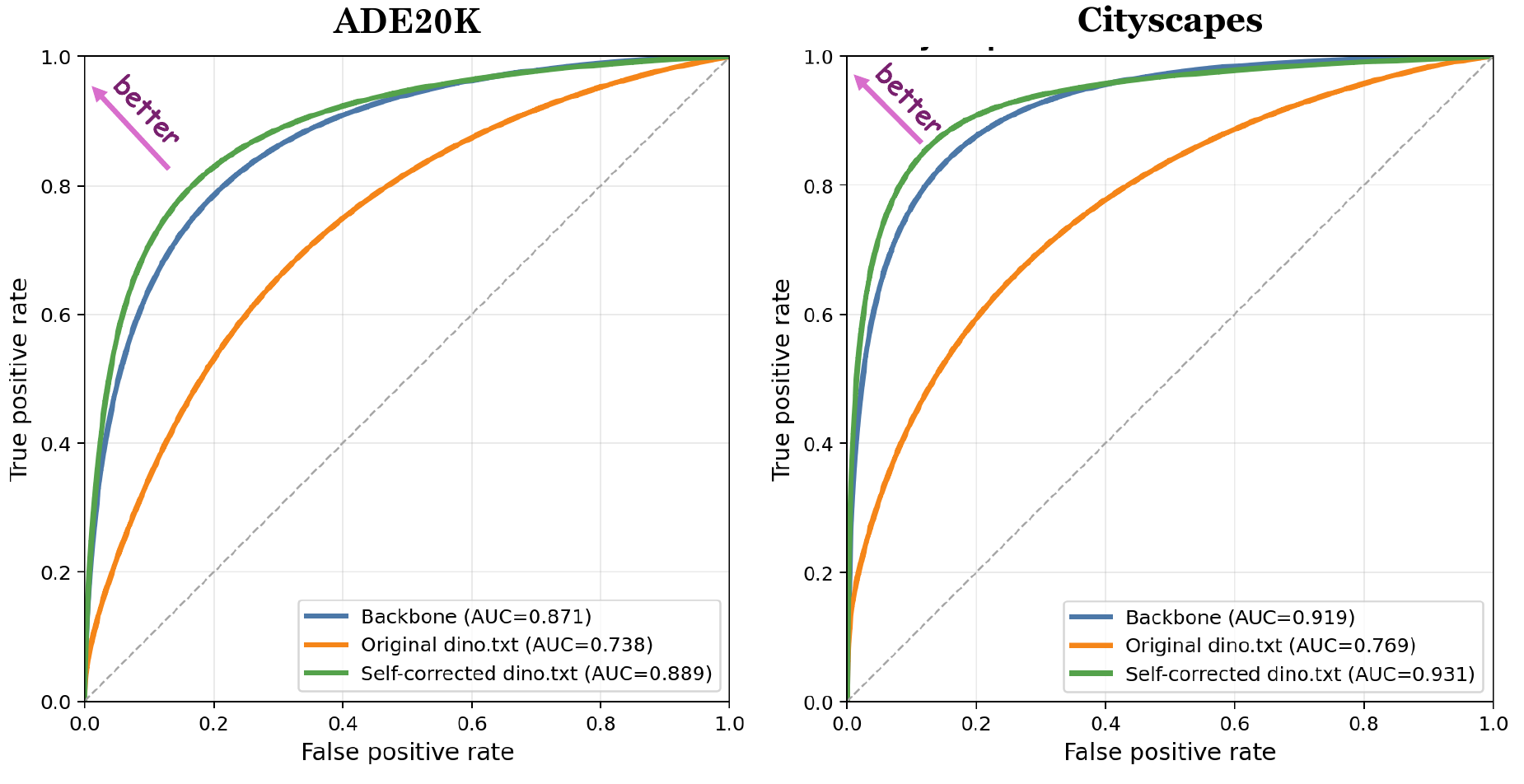}
  \caption{ROC-AUC analysis on \texttt{dino.txt} to evaluate the effect of attention correction on semantic coherence.}
  \label{fig:ROC}
\end{figure}

\begin{table}[!htbp]
\centering
\small
\setlength{\tabcolsep}{4.0pt}
\begin{tabular}{lccc}
\toprule
Setting & ACDC19 & Mapi30 & BDD19 \\
\midrule
$\lambda_1=0.4$ & 49.5 & 44.1 & 46.5 \\
$\lambda_1=0.5$ (default) & \textbf{50.0} & \textbf{44.8} & \textbf{47.1} \\
$\lambda_1=0.6$ & 49.9 & 44.5 & 46.8 \\
$\lambda_1=0.7$ & 49.3 & 43.9 & 46.2 \\
\midrule
$\lambda_2=0.4$ & 49.7 & 44.2 & 46.6 \\
$\lambda_2=0.5$ (default) & \textbf{50.0} & \textbf{44.8} & \textbf{47.1} \\
$\lambda_2=0.6$ & 50.0 & 44.6 & 46.9 \\
$\lambda_2=0.7$ & 49.4 & 44.0 & 46.3 \\
\midrule
$\lambda_{\alpha}=1.0$ & 49.2 & 43.7 & 45.9 \\
$\lambda_{\alpha}=1.3$ & 49.8 & 44.4 & 46.7 \\
$\lambda_{\alpha}=1.5$ (default) & \textbf{50.0} & \textbf{44.8} & \textbf{47.1} \\
$\lambda_{\alpha}=1.7$ & 49.9 & 44.5 & 46.8 \\
$\lambda_{\alpha}=2.0$ & 49.4 & 44.1 & 46.2 \\
\bottomrule
\end{tabular}
\caption{Hyperparameter ablation of selection and allocation.}
\label{tab:appendix_hyperparameter_ablation}
\end{table}

\paragraph{Hyperparameters for selection and allocation.}
We also study the sensitivity of \TEA to the key hyperparameters. For each ablation, we vary one hyperparameter and keep the remaining settings fixed to the default configuration. We report the results on ACDC19, Mapi30, and BDD19 to cover adverse weather, road-specific labels, and large-scale driving scenes.
As shown in Tab.~\ref{tab:appendix_hyperparameter_ablation}, \TEA is overall robust to moderate changes of the key hyperparameters, since the performance fluctuations remain small across all three benchmarks. The default setting $\lambda_1=0.5$ and $\lambda_2=0.5$ consistently provides the best trade-off. We also observe that $\lambda_{\alpha}$ is slightly more sensitive than $\lambda_1$ and $\lambda_2$. Values that are either too small or too large reduce performance, while the default value \(\lambda_\alpha=1.5\) yields the most stable results. They support our default configuration as a reasonable and robust point.

\subsection{More visualization results}
Figure~\ref{fig:segvis} presents additional qualitative comparisons on the fog, night, rain, and snow conditional domains. Across them, SFP, ProxyCLIP, and NACLIP frequently produce fragmented predictions and cross-category leakage when local appearance cues become weak or ambiguous. The errors are especially visible at the boundaries between large regions, such as `\textit{road}' and `\textit{sidewalk}', `\textit{building}' and `\textit{wall}'.
In contrast, \TEA consistently produces more precise segmentation maps that are closer to the ground truth map. The improvement remains consistent across all four conditions: \TEA reduces background interference in fog and rain, and maintains clearer semantic separation under the low contrast of night and the appearance changes caused by snow.

\end{document}